\pdfoutput=1
\documentclass[letterpaper]{article}

\usepackage[preprint]{aaai2027}
\usepackage[hyphens]{url}
\usepackage{graphicx}
\usepackage{natbib}
\usepackage{caption}
\usepackage{booktabs}
\usepackage{amsmath,amssymb}

\newcommand{\method}{\textsc{ReAnchor}}

\graphicspath{{figures/}}

\title{Autoregressive-to-Block-Diffusion Transfer Needs Its Anchor}
\author{
Haibo Feng\textsuperscript{1,2,3,}\footnotemark[3],
Ruiqi Liang\textsuperscript{3,}\footnotemark[2]\textsuperscript{,}\footnotemark[3],
Dongyang Jin\textsuperscript{1},
Huanyu Wang\textsuperscript{3},\\
Jianguo Li\textsuperscript{3},
Hanyang Peng\textsuperscript{2,}\footnotemark[1],
Shiqi Yu\textsuperscript{1,4,}\footnotemark[1]
}
\affiliations{
\textsuperscript{1}Department of Computer Science and Engineering, Southern University of Science and Technology\\
\textsuperscript{2}Pengcheng Laboratory, Shenzhen, China\quad
\textsuperscript{3}Ant Group, Hangzhou, China\\
\textsuperscript{4}Guangdong Provincial Research Center of Trusted Intelligent Computing Engineering Technology, SUSTech\\
\texttt{\{12443031,12332451\}@mail.sustech.edu.cn, yusq@sustech.edu.cn, penghy@pcl.ac.cn}\\
\texttt{2301210059@pku.edu.cn, huanyuhello@zju.edu.cn, lijg.zero@antgroup.com}
}

\begin{document}

\makeatletter
\gdef\@thanks{%
  \footnotetext[1]{Corresponding authors.\quad\textsuperscript{\textdagger}Project leader.}%
  \footnotetext[3]{These authors contributed equally and share first authorship.}%
}
\makeatother
\maketitle

\begin{abstract}
Block-diffusion (BD) language models have recently emerged as a promising paradigm for parallel language generation without a fixed token-by-token order.
In this paper, we identify and characterize a structural failure mode in transferring pretrained autoregressive (AR) checkpoints to BD models.
This failure arises when standard BD lets the first token attend to the rest of its block instead of only to itself: later tokens can still attend to the first token, but their attention no longer concentrates there.
We propose a simple yet effective solution, ReAnchor, that makes one token in the first denoising block attend only to itself while leaving all other rows of the BD attention mask unchanged, thereby supplying a singleton-anchor slot.
We show that ReAnchor restores much of the attention to the first token before adaptation, maintains the recovered pattern through continued training, and scores higher than standard BD on all six evaluated downstream benchmarks.
More broadly, these results motivate structural-role compatibility in checkpoint transfer: the target attention mask should preserve or recreate the conditions that allow attention roles learned by the source model to continue functioning.
Code is available at \url{https://github.com/Fenghaibo-git/ReAnchor}.
\end{abstract}

\section{Introduction}

Reusing pretrained checkpoints across generation paradigms offers a practical alternative to training a new model for each paradigm.
Block-diffusion (BD) language models make this opportunity especially relevant: they enable parallel generation without a fixed token-by-token order, while acquiring strong language capabilities from scratch remains costly.
Recent methods therefore initialize BD models from mature autoregressive (AR) checkpoints and adapt their objectives, corruption processes, attention masks, and decoding procedures through continued pretraining \citep{gong2025scaling,fu2025efficient,tian2025next,bie2025llada2,bie2026llada2}.
These conversions retain the pretrained weights but use a different attention mask.
We find that the new mask disperses the attention previously concentrated on the first token even before BD training begins.
Restoring only that token's self-only row largely recovers the AR pattern.

\newpage
\begin{figure*}[t]
\centering
\begin{minipage}[t]{0.62\textwidth}
\vspace{0pt}
\centering
\includegraphics[width=\linewidth]{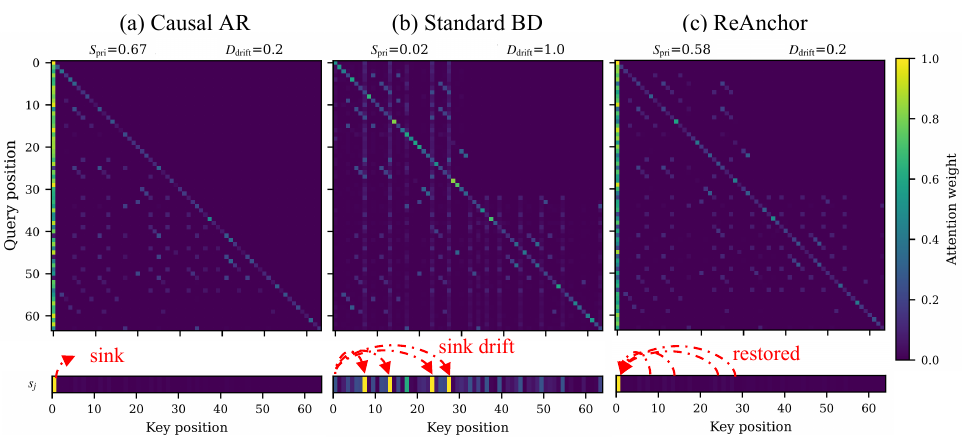}
\end{minipage}\hfill
\begin{minipage}[t]{0.36\textwidth}
\vspace{0pt}
\centering
\includegraphics[width=\linewidth]{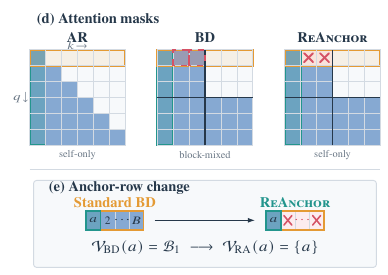}
\end{minipage}
\caption{\textbf{Standard BD disperses attention from a still-visible
inherited anchor; restoring one query row brings much of the anchor-centered
pattern back.}
\textbf{Left, panels (a)--(c), measured:}
Using fixed Ling weights, input, and position IDs with no BD training,
Layer~3, Head~9 shows causal AR concentrating on column~\(a\), standard BD
dispersing it across the first block, and \method{} bringing much of the stripe
back.
The strips report column absorption \(s_j\) on the 64-token sequence.
\textbf{Right, panels (d)--(e), attention masks:}
standard BD replaces \(a\)'s AR self-only row with first-block mixing;
\method{} restores only this row, leaving all other rows and later-query access
to column~\(a\) unchanged.}
\label{fig:reanchor_overview}
\end{figure*}

Attention sinks provide a concrete source-side role.
In mature AR models, later queries often concentrate substantial attention on the initial position even when the token carries little semantic content \citep{gu2025attention}.
Retaining that token's key/value state can stabilize streaming generation under sliding-window attention \citep{xiao2024efficient}, making the pattern operational rather than merely visual.
Under causal visibility, the initial position combines a self-only query row with a key/value column available to every later query.
This row--column topology gives the role a direct layerwise signature---first-column absorption across heads and layers---and supplies the source baseline for transfer.

Standard BD initially appears compatible with this role because later queries can still reach the inherited first-token column.
Figure~\ref{fig:reanchor_overview}(a)--(b) shows that reachability is insufficient: with checkpoint and input fixed, attention concentrated on the inherited outlet under causal AR visibility disperses across the first block under standard BD visibility.
Figure~\ref{fig:reanchor_overview}(c) shows that \method{} brings much of this concentration back, while Figure~\ref{fig:reanchor_overview}(d)--(e) depicts the corresponding one-row mask intervention: only the first token's self-only query row is restored, and every other BD attention row remains unchanged.
We call this immediate redistribution \emph{sink drift}: replacing causal visibility with BD visibility redistributes measured absorption away from the source-learned outlet across layers before continued pretraining (Figure~\ref{fig:layerwise_absorption}).
Prior work studies how attention sinks form and observes moving or dispersed sinks in trained masked diffusion language models \citep{gu2025attention,peng2026emergence,rulli2026attention,dai2026floating}; sink drift instead isolates the redistribution of an inherited outlet at the AR-to-BD transfer boundary.

The routing difference remains visible throughout continued pretraining (Figure~\ref{fig:drift_training}).
Across seven routing snapshots spanning 100B--700B continued-pretraining tokens, standard BD already exhibits high drift at 100B, remains far from the fixed AR reference through 700B, and follows a non-monotonic path.
The matched row-preserving condition stays lower, nearly flat, and closer to AR.
The fixed-weight counterfactual directly identifies first-column routing, while the training trajectory establishes that the routing difference persists.
Together, these observations show that destination reachability is only one side of transfer compatibility: the target graph must also support the state-construction condition under which a learned role is expressed.

This structural account suggests a minimal test.
\method{} supplies one designated token in the first BD block with a self-only update while retaining the rest of the BD mask, with no added parameters, tokens, losses, or modules.
\method{}@0 denotes the first-token condition (zero-indexed anchor row~0),
whereas \method{}@4 denotes the fifth-token condition (anchor row~4).
Across Qwen3-0.6B-Base and Qwen3-1.7B, both \method{}@0 and \method{}@4 achieve a higher RULER-16K score \citep{hsieh2024ruler} than standard BD, with \method{}@4 slightly higher than \method{}@0 for both source checkpoints.
The first-token outlet is therefore where the transfer failure becomes directly visible, whereas the shifted controls point to the singleton slot, rather than first-token identity alone, as the broader structural object.

The main trained transfer shows that the same intervention is associated with broader task gains.
In the matched 16B Ling transfer at 500B tokens, \method{}@0 scores 65.47 on Avg.-6, versus 63.40 for standard BD, and is higher than standard BD on each of the six primary metrics.
The fixed-weight experiment establishes the routing effect; the trained Ling and Qwen comparisons document the associated task behavior across the evaluated sparse and dense settings.
More broadly, these results motivate \emph{structural-role compatibility}: checkpoint transfer should consider not only whether parameters, objectives, and decoding procedures can be reused, but also whether the target visibility graph preserves or re-supplies the conditions that let source-learned roles remain expressible.
These results show that preserving a single self-only anchor row is sufficient to retain the inherited first-token routing pattern and improve AR-to-BD transfer across the evaluated settings.

\FloatBarrier
\section{When an Inherited Anchor Remains Visible but Loses Its Routing Role}
\label{sec:sink_drift}

As shown in Figure~\ref{fig:reanchor_overview}, replacing causal visibility with standard block-diffusion (BD) visibility changes a recognizable attention-routing pattern in a pretrained autoregressive (AR) checkpoint.
The appeal of AR-to-BD transfer lies precisely in carrying capabilities acquired through causal pretraining into a different generation paradigm.
Surprisingly, with the pretrained checkpoint and tokenized input held fixed, the inherited first-token outlet receives markedly less attention before any BD optimization, even though its key/value column remains accessible to later queries.
This raises a focused question: which aspect of the visibility substitution redistributes attention away from an outlet that remains reachable?
Although this question concerns AR-to-BD checkpoint transfer more broadly, we focus our analysis on the pretrained Ling checkpoint.

\subsection{Characterizing Sink Drift at the AR-to-BD Transfer Boundary}
\label{subsec:observing_drift}

\paragraph{Sink drift is a loss of absorption at a reachable inherited outlet.}
We seek a quantitative way to characterize the attention-routing change that
appears when a pretrained AR checkpoint is placed under BD visibility.
The clearest difference is not whether later queries can reach the first-token
column---they can under both masks---but how much attention that column
actually receives.
Figure~\ref{fig:reanchor_overview}(a)--(b) applies causal AR and standard-BD
visibility to the same pretrained Ling checkpoint \citep{team2025every} and
the same tokenized 64-token sequence.
Under causal visibility, queries throughout the sequence concentrate
substantial attention on the first-token column, producing a pronounced
vertical stripe.
Under standard BD, this concentration disperses across positions in the first
denoising block.
We refer to this loss of realized attention at an inherited but still
accessible outlet as \emph{sink drift}.

\paragraph{Column absorption quantifies the realized routing load.}
Let $A_{ij}^{\ell,h}(\theta,M,x)$ denote the post-softmax attention from query~$i$ to key~$j$ in layer~$\ell$ and head~$h$, for checkpoint parameters~$\theta$, visibility mask~$M$, and tokenized input~$x$.
Masked entries have zero attention, and $\mathcal{Q}(x)$ denotes the valid, non-padding query positions.
We define the \emph{column absorption} of position~$j$ as
\begin{equation}
s_j^{\ell,h}(\theta,M,x)
=
\frac{1}{|\mathcal{Q}(x)|}
\sum_{\substack{i\in\mathcal{Q}(x)\\ i\neq j}}
A_{ij}^{\ell,h}.
\label{eq:attn_load}
\end{equation}
The diagonal is excluded so that the quantity records attention received from other queries rather than a token's unavoidable self-attention.
The common denominator keeps the scale identical across columns and visibility conditions.
A large $s_j^{\ell,h}$ thus means that many queries use column~$j$ as a shared destination; it does not specify what information that token stores.

Let $a$ denote the inherited first-token position,
$\mathcal{D}=\{x_n\}_{n=1}^{800}$ the fixed multi-domain collection of clean
benchmark inputs, and $\mathcal{H}_{\ell}$ the set of all attention heads at
layer~$\ell$.
We aggregate the inherited outlet's layerwise routing load as
\begin{equation}
S_{\mathrm{pri}}^{\ell}(\theta,M)
=
\frac{1}{800|\mathcal{H}_{\ell}|}
\sum_{n=1}^{800}
\sum_{h\in\mathcal{H}_{\ell}}
s_a^{\ell,h}(\theta,M,x_n).
\label{eq:primary_absorption}
\end{equation}
The same examples, tokenization, position IDs, valid-query rule, and heads are
reused for every mask, making the comparison paired at the input--head level.

\begin{figure}[t]
\centering
\begin{minipage}[c]{0.075\columnwidth}
\centering
\rotatebox[origin=c]{90}{%
  \footnotesize First-token absorption \(S_{\mathrm{pri}}^{\ell}\)%
}
\end{minipage}%
\hfill
\begin{minipage}[c]{0.91\columnwidth}
\centering
\includegraphics[
  width=\linewidth,
  trim=9pt 0pt 0pt 12pt,
  clip
]{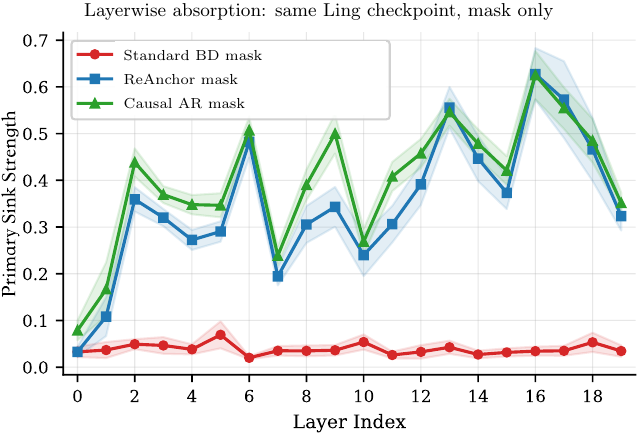}
\end{minipage}
\caption{\textbf{Sink drift extends beyond the displayed head.}
For the same Ling weights and fixed 800-sequence set,
\(S_{\mathrm{pri}}^{\ell}\) reports mean first-token absorption under each
mask; bands show one sample standard deviation over input--head pairs.}
\label{fig:layerwise_absorption}
\end{figure}

\paragraph{Sink drift appears at the visibility-substitution boundary.}
The comparison in Figure~\ref{fig:reanchor_overview} is performed before any
BD optimization.
The checkpoint parameters, tokenized inputs, and position IDs are fixed; only
the visibility mask changes.
Consequently, the token occupying position~$a$ is unchanged in both identity
and positional index, and its key/value column remains accessible to later
queries under standard BD.
The reduction in first-column absorption therefore occurs when the visibility
graph is substituted: preserving the destination column alone does not
preserve the routing load assigned to it under causal visibility.

\paragraph{The redistribution is not confined to the displayed head.}
In Figure~\ref{fig:reanchor_overview}(a)--(c), $S_{\mathrm{pri}}$
denotes $s_a$ for Layer~3, Head~9. The strips show relative column
absorption within each 64-token panel. Drift is rounded to one
decimal place.
Figure~\ref{fig:layerwise_absorption} extends the comparison to all
800 inputs and all heads at transfer initialization.
At each layer, points report mean first-column absorption over the
input--head pairs, and shaded bands show mean $\pm$ one sample
standard deviation. Standard BD remains substantially below the
causal source profile across the plotted layers, consistent with the
redistribution observed in the displayed head.

Figure~\ref{fig:reanchor_overview} connects the recovered stripe on the left
in panel~(c) to the one-row mask intervention on the right in
panels~(d)--(e).
Restoring only the first token's self-only query row moves both the displayed
stripe and the population-level absorption profile in
Figure~\ref{fig:layerwise_absorption} toward the causal reference without
restoring the complete causal mask.
The next subsection isolates this row--column difference with a matched
one-row counterfactual.

\subsection{Hypothesis and Remediation: A Singleton-Anchor Slot}
\label{subsec:visibility}
\label{subsec:reanchor_method}

These observations motivate the following structural hypothesis: the
first-position outlet inherited from causal pretraining is
supported by the conjunction of a self-only query row and a key/value column
visible to later queries.
The column makes the position available as a shared destination, while the
row determines how the layerwise state exposed at that destination is
constructed.
We call this conjunction a \emph{singleton-anchor slot}.
Within-block mixing is central to BD's ability to update several tokens
together.
On this account, the transfer mismatch arises when this topology is applied
uniformly to the first denoising block, removing the only self-only query row
supplied by the causal source graph.

For a visibility mask~$M$, let $\mathcal{V}_{M}(i)$ denote the key/value
positions that query~$i$ can attend to, and let $\mathcal{C}_{M}(j)$ denote
the query positions that can attend to key/value position~$j$.
Since $M_{ij}=0$ indicates an allowed attention connection, we define
\begin{equation}
\mathcal{V}_{M}(i)=\{j:M_{ij}=0\},
\qquad
\mathcal{C}_{M}(j)=\{i:M_{ij}=0\}.
\label{eq:visible_set}
\end{equation}

For the inherited first token $a=1$, causal AR restricts its attention to
itself, so $\mathcal{V}_{\mathrm{AR}}(a)=\{a\}$.
Under standard BD, the anchor query can attend to every position in the
first denoising block $\mathcal{B}_1=\{1,\ldots,B\}$, giving
$\mathcal{V}_{\mathrm{BD}}(a)=\mathcal{B}_1$.
Under both masks, the anchor remains visible to itself and all later
queries, so $\mathcal{C}_{\mathrm{AR}}(a)=\mathcal{C}_{\mathrm{BD}}(a)$.
Thus, BD changes how the anchor constructs its attention output while
preserving which queries can access its key/value position.

For one attention head, this row difference changes the anchor contribution
from $o_a^{\ell,h}=v_a^{\ell,h}$ under self-only visibility to
\begin{equation}
o_a^{\ell,h}(\mathrm{BD})
=
\sum_{j\in\mathcal{B}_1}
A_{aj}^{\ell,h}v_j^{\ell,h}.
\label{eq:anchor_update}
\end{equation}
under standard BD.
Residual, normalization, and MLP pathways continue to transform the anchor
in both cases; the intervention concerns the attention input used to
construct the state subsequently exposed through its key/value column.

We therefore introduce \method{}.
Starting from standard BD, it designates one existing position as the anchor
and defines
\begin{equation}
\mathcal{V}_{\mathrm{RA}}(i)
=
\begin{cases}
\{a\}, & i=a,\\
\mathcal{V}_{\mathrm{BD}}(i), & i\neq a.
\end{cases}
\label{eq:reanchor_visibility}
\end{equation}
Equation~\ref{eq:reanchor_visibility} restores the singleton row while
preserving every non-anchor query row and the complete receiving set of the
anchor column:
$\mathcal{C}_{\mathrm{RA}}(a)=\mathcal{C}_{\mathrm{BD}}(a)$.
In the fixed-weight counterfactual, standard BD and \method{}@0 therefore use
the same checkpoint, inputs, position IDs, and accessible destination column;
only the way query~$a$ constructs its attention update changes.

Figure~\ref{fig:reanchor_overview} summarizes this row change on the right in
panels~(d)--(e) and shows the resulting attention pattern on the left in
panel~(c).
Restoring row~$a$ increases first-column attention in the
displayed head, while the absorption strip and layerwise
$S_{\mathrm{pri}}^{\ell}$ in Figure~\ref{fig:layerwise_absorption} move from
the standard-BD profile toward the causal reference.
The recovery is substantial rather than exact.
Within this fixed-weight comparison, the one-row intervention is therefore
sufficient to recover much of the measured routing profile without
reinstating causal visibility elsewhere.

For the default first-position anchor in a block of size~$B$,
Equation~\ref{eq:reanchor_visibility} is equivalently implemented by changing
the block schedule
\[
[B,B,\ldots]
\;\longrightarrow\;
[1,B{-}1,B,\ldots].
\]
The singleton is treated as a completed first block.
Positions $2,\ldots,B$ retain access to the singleton and to every other
position in the remainder of the original first block, so their visible sets
are exactly those of standard BD.
\method{} consequently preserves sequence length and model size and adds no
token, parameter, loss term, or architectural module.
Method suffixes use zero-based indexing: \method{}@0 and \method{}@4
designate the first and fifth tokens, respectively.
Token indices in the equations are one-based.

The released Qwen code excludes index~0 for BD and \method{}@0
and index~4 for \method{}@4 from corruption and reconstruction.
Both methods use the same generation loop. Prompt anchors require
no additional forward pass during prefill.
For \method{}@4, only token~5 has self-only visibility. Tokens~1--4
and~6--32 retain standard BD visibility.
Appendices~\ref{app:reanchor_mask} and~\ref{app:additional_qwen} detail anchor handling and Qwen inference costs.

The inherited first position is the natural default for \method{}@0 because the causal source
checkpoint exhibits the sink pattern there.
The same row--column topology can, however, be assigned to another existing
position in the first denoising block while leaving all other query rows
unchanged.
This yields a direct empirical prediction: if the singleton slot is the
relevant structural object, \method{}@4 should also support improved trained
behavior without occupying the inherited outlet.

The evidence in this section is scoped to the transfer boundary: it
establishes the effect of the self-only row on the measured routing endpoint
at fixed weights.
Section~\ref{sec:experiments} separately examines persistence through
continued training, downstream task profiles, shifted placement, and transfer
budgets.
Together, these analyses build three layers of evidence: the fixed-weight
routing effect, its persistence during transfer, and the task profiles of
trained conditions.
A complete account of the information stored at the anchor and its downstream
mediation forms a separate mechanistic question.

\FloatBarrier

\section{Experiments}
\label{sec:experiments}

In this section, we validate \method{} by transferring pretrained
autoregressive checkpoints to block-diffusion models.
We evaluate its effects on attention routing and downstream performance, and
compare it with alternative sink treatments.
We then ablate \method{} placement, transfer budget, and attention geometry
to characterize when \method{} is effective.

\subsection{Transfer Settings}
\label{subsec:exp_setup}

As \method{} modifies only one query row of the attention mask, it can be
readily incorporated into AR-to-BD transfer pipelines that implement block
visibility through attention masking.
We evaluate it in complementary settings spanning model architecture (sparse
MoE and dense Transformers), attention topology (standard full attention and
mixed sliding-window/full attention), and adaptation recipe (full CPT--SFT
and limited SFT), briefly described below.

\paragraph{Ling-mini-base-2.0.}
Our primary setting starts from the 16B sparse-MoE Base checkpoint
\texttt{inclusionAI/\allowbreak Ling-mini-base-2.0}
\citep{team2025every}.
All Ling conditions share the same AR initialization and CPT--SFT pipeline
while varying the attention condition.
The 700B-token Ling CPT run used 128 NVIDIA B200 GPUs for approximately
11 days, while the subsequent three-epoch SFT used 32 NVIDIA B200 GPUs for
approximately 9 hours.
This matched trajectory allows us to follow routing at intermediate CPT
checkpoints and to compare complete downstream task profiles at 500B.
In addition to standard full-attention BD, we train a mixed-attention Ling
variant by replacing full-attention layers with sliding-window attention to
obtain a 4:1 SWA-to-full layer ratio.
The sparse-window comparisons share this backbone and vary only the outlet
policy.

\paragraph{Dense Qwen3 transfers.}
To examine trained \method{} placement beyond the Ling setting, we
additionally transfer \texttt{Qwen3-0.6B-Base} and
\texttt{Qwen3-1.7B} \citep{yang2025qwen3}.
For the placement comparison, both checkpoints use the same subset of
\texttt{Step-3.5-Flash-SFT}~\citep{stepfun2026step35sft} and a shared
limited-SFT protocol.
Within each checkpoint, we compare standard BD, \method{}@0, and
\method{}@4, retaining the selected visibility condition
throughout SFT and evaluation.
Together with Ling, these settings broaden the study across sparse and dense
architectures, multiple model scales, and Base and post-trained
instruction-following source checkpoints.

The original experiments use
\texttt{dFactory}~\citep{dfactory} for training,
\texttt{dInfer}~\citep{dinfer} for inference, and
\texttt{OpenCompass}~\citep{2023opencompass} for evaluation.
Further implementation and evaluation details are provided in
Appendix~\ref{app:repro_setup}.

\subsection{Evaluation of the Proposed Solution}
\label{subsec:trained_transfer}

\begin{table*}[!t]
\centering
\begingroup
\footnotesize
\setlength{\tabcolsep}{3.0pt}
\begin{tabular*}{\textwidth}{@{\extracolsep{\fill}}lrrrrrrr@{}}
\toprule
Method & Avg.-6 & MMLU-P & GPQA & MBPP & GSM8K & IFEval & RULER-16K \\
\midrule
Standard BD & 63.40 & 46.57 & 16.16 & 78.45 & 90.14 & 64.33 & 84.75 \\
\textsc{SinkBias} & 65.30 & 48.40 & 17.68 & 79.63 & 91.13 & 64.70 & \textbf{90.24} \\
\textsc{Gate} & 64.69 & 46.17 & 18.18 & \textbf{81.50} & \textbf{91.74} & 64.14 & 86.41 \\
\addlinespace[1pt]
\method{} & \textbf{65.47} & \textbf{49.54} & \textbf{18.69} & 79.39 & 91.21 & \textbf{65.25} & 88.76 \\
\bottomrule
\end{tabular*}
\endgroup
\caption{\textbf{\method{} improves standard BD across all six primary
metrics in the matched Ling transfer.}
All conditions use the same 500B CPT--SFT recipe.
Default evaluation schedules are $[32,32,\ldots]$ for standard BD and
$[1,31,32,\ldots]$ for \method{}@0.
Table~\ref{tab:first_block_size} evaluates both checkpoints under matched
first-block geometries.
Avg.-6 is the arithmetic mean of the six displayed metrics.}
\label{tab:main_transfer_controls}
\end{table*}

\begin{figure}[!htbp]
\centering
\includegraphics[width=0.90\linewidth]{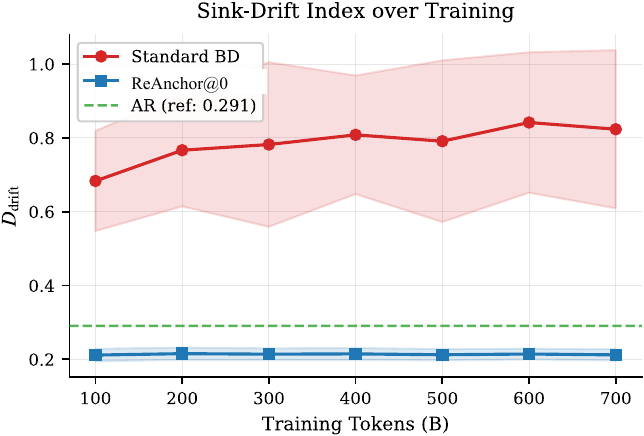}
\caption{\textbf{\method{} exhibits lower drift than standard BD
during Ling transfer.}
Mean sink-drift index at seven CPT checkpoints from 100B to 700B tokens.
Lower values indicate a smaller share of absorption assigned to
selected non-anchor positions.
Bands show one sample standard deviation across input--head pairs from the
fixed 800-sequence diagnostic set.}
\label{fig:drift_training}
\end{figure}

Figure~\ref{fig:reanchor_overview} pairs the fixed-weight routing effect on the
left---standard BD disperses attention from the inherited anchor and
\method{} restores much of it---with the one-row intervention on the right.
To quantify whether this effect persists during adaptation, we evaluate the
same fixed 800-sequence diagnostic set at seven Ling CPT checkpoints.
Figure~\ref{fig:drift_training} reports the resulting sink-drift index, which
measures the fraction of selected sink-like absorption assigned to non-anchor
positions.
The index measures relative allocation and does not determine absolute anchor absorption.
\method{} has a lower sink-drift index than standard BD at every reported
checkpoint, confirming that the routing difference observed at transfer
initialization remains visible throughout the Ling training trajectory.
The metric definition and a separate robustness analysis on a frozen Qwen
BD checkpoint are provided in Appendix~\ref{app:drift_metric}.

\paragraph{Downstream performance.}
The preceding analysis shows that the routing pattern restored by
\method{} remains measurable during adaptation.
We next examine whether the one-row intervention affects the quality of the
transferred models.
Table~\ref{tab:main_transfer_controls} reports six downstream benchmarks for
Ling models trained with the same 500B CPT--SFT recipe.
\method{} raises Avg.-6 from 63.40 to 65.47 and is higher than standard BD on
MMLU-Pro~\citep{wang2024mmlu}, GPQA~\citep{rein2023gpqa},
MBPP~\citep{austin2021program}, GSM8K~\citep{cobbe2021training},
IFEval~\citep{zhou2023instruction}, and
RULER-16K~\citep{hsieh2024ruler}.
The improvement is therefore distributed across the complete task profile
rather than being carried by a single benchmark.

For comparison, Table~\ref{tab:main_transfer_controls} includes two
alternatives trained with the same Ling recipe: \textsc{SinkBias} adds a
virtual denominator outlet, while \textsc{Gate} scales the attention output.
Implementation details and a separate frozen-weight Qwen comparison appear
in Appendices~\ref{app:setup_aggregation} and~\ref{app:additional_qwen}, respectively.
\textsc{SinkBias} obtains the highest RULER-16K score, while \textsc{Gate}
performs best on MBPP and GSM8K.
\method{} obtains the highest overall average together with the highest
MMLU-Pro, GPQA, and IFEval scores.
The three outlet treatments therefore produce distinct task profiles under
the matched Ling setting.

\paragraph{Attention-outlet policies under mixed attention.}
As described in Section~\ref{subsec:reanchor_method}, \method{} supplies a
singleton outlet through a self-only query row.
We next compare joint outlet-construction and layer-coverage policies under
restricted visibility.

All models use the same mixed attention structure with a 4:1 ratio of
sliding-window to full-attention layers and a sliding-window size of 512.
After 100B tokens of CPT, the models continue with SFT under their
corresponding outlet conditions.
The data, optimization procedure, and mixed attention backbone are shared
across all conditions.

Plain SWA adds no persistent cross-window outlet to its sliding-window
layers, while its full-attention layers use standard BD.
In sliding-window layers, both StreamingLLM~\citep{xiao2024efficient} and
\method{} retain one always-visible anchor KV beyond the 512-token local
window.
StreamingLLM uses self-only anchors in the sliding-window layers, covering
80\% of layers, while its full-attention layers retain standard BD.
\method{} uses a self-only anchor row in all layers.

\begin{table}[!htbp]
\centering
\begingroup
\footnotesize
\setlength{\tabcolsep}{2.5pt}
\begin{tabular}{lrrrrr}
\toprule
Method & Avg. & MMLU-P & GPQA & MBPP & GSM8K \\
\midrule
Plain SWA & 51.78 & 37.26 & 9.60 & 72.60 & 87.64 \\
StreamingLLM & 53.89 & 40.64 & 14.14 & \textbf{73.07} &
\textbf{87.72} \\
\method{} & \textbf{54.28} & \textbf{43.32} & \textbf{14.65} &
71.90 & 87.26 \\
\bottomrule
\end{tabular}
\endgroup
\caption{\textbf{The evaluated outlet regimes show an ordered increase in
average performance under mixed attention.}
All conditions use the same 4:1 SWA-to-full layer ratio, 512-token window,
and 100B CPT followed by SFT.
Avg. is the arithmetic mean of the four displayed benchmarks.}
\label{tab:swa_outlet_coverage}
\end{table}

The three conditions form progressively broader outlet regimes.
Plain SWA provides no additional cross-window outlet, StreamingLLM retains an
initial-token outlet only in the sliding-window layers, and \method{} supplies
a self-contained singleton outlet in every layer.
The average scores are ordered as Plain SWA (51.78), StreamingLLM (53.89),
and \method{} (54.28).
The 0.39-point mean advantage over StreamingLLM reflects higher
MMLU-Pro and GPQA scores and lower MBPP and GSM8K scores.
Table~\ref{tab:swa_outlet_coverage} compares joint outlet policies.

Together with the full-attention Ling results, this ablation reveals the same
pattern under two attention structures:
models benefit when later queries retain access to a stable attention outlet.
In standard full-attention BD, the inherited column remains visible but no
longer carries a state generated by a self-only row.
Under sliding-window attention, persistent outlet visibility must also be
maintained across the local window.
\method{} combines persistent anchor-KV retention with a self-only anchor
row: retention ensures access, while the row edit governs the anchor's
attention update.

\subsection{The Attention Outlet Follows the Designated Singleton}
\label{subsec:qwen_shifted_anchor}

The inherited attention sink occupies the first position in the source AR
model.
We next examine whether this role is tied to the inherited token identity or
can be assigned to another position.
This gives a testable prediction: if a shared attention outlet arises from
the singleton visibility condition---a self-only query row whose key/value
column remains visible to later queries---then relocating this condition
while keeping the remaining visibility pattern unchanged should relocate the
outlet as well.

\begin{figure}[!tb]
\centering
\includegraphics[width=\columnwidth]{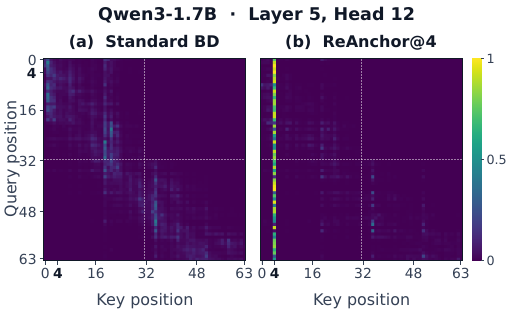}
\caption{\textbf{Attention to the fifth token before BD training.}
Standard BD (left) and \method{}@4 (right) use 32-token blocks.
Only query row~4 differs, with visibility restricted to key~4
under \method{}@4. Layer, head, and token indices are zero-based.}
\label{fig:qwen_shifted_outlet}
\end{figure}

\paragraph{Relocating the attention outlet.}
Figure~\ref{fig:qwen_shifted_outlet} compares two visibility masks
on a new 64-token input with the pretrained Qwen3-1.7B weights,
position IDs, layer, and head held fixed. Column absorption
(Eq.~\ref{eq:attn_load}) is maximal at key~19 under BD and at
key~4 under \method{}@4. Absorption at key~4 increases from
0.011 to 0.681. Under \method{}@4, 60 of the 63 non-anchor queries
assign their largest attention weight to key~4.
Appendix~\ref{app:cross_model_shifted} provides the causal reference and
results for two additional models \citep{touvron2023llama}.

\paragraph{Trained singleton placement.}
We then quantitatively evaluate whether the relocated singleton remains
effective after adaptation.
We train Qwen3-0.6B-Base and Qwen3-1.7B with the singleton placed either at
the inherited first position or at the fifth position.
For each source checkpoint, all three attention conditions use the same
training data and procedure.

As reported in Table~\ref{tab:qwen_singleton_placement}, both \method{}
placements score higher than standard BD in both transfer settings.
On Qwen3-0.6B-Base, \method{}@0 and \method{}@4 improve RULER-16K by 0.56
and 0.96 points, respectively.
On Qwen3-1.7B, the corresponding improvements are 0.85 and 1.03 points.
Appendix~\ref{app:qwen_ruler_breakdown} provides the full RULER-16K subtask
breakdown.

\begin{table}[!htb]
\centering
\begingroup
\footnotesize
\setlength{\tabcolsep}{2.0pt}
\begin{tabular}{lccc}
\toprule
Source checkpoint & Standard BD & \method{}@0 & \method{}@4 \\
\midrule
Qwen3-0.6B-Base
& 46.49
& \textbf{47.05}\,{\scriptsize\textcolor{green!50!black}{($\uparrow$0.56)}}
& \textbf{47.45}\,{\scriptsize\textcolor{green!50!black}{($\uparrow$0.96)}} \\
Qwen3-1.7B
& 72.56
& \textbf{73.41}\,{\scriptsize\textcolor{green!50!black}{($\uparrow$0.85)}}
& \textbf{73.59}\,{\scriptsize\textcolor{green!50!black}{($\uparrow$1.03)}} \\
\bottomrule
\end{tabular}
\endgroup
\caption{\textbf{\method{} scores higher than standard BD at both singleton
placements.}
We report RULER-16K scores.
Green parenthetical values denote absolute improvements over the
corresponding standard-BD result.
The complete subtask results are provided in Appendix~\ref{app:qwen_ruler_breakdown}.}
\label{tab:qwen_singleton_placement}
\end{table}

At fixed weights, the attention outlet in the selected head
follows the designated singleton to the fifth position. Both trained
placements also improve RULER-16K over standard BD. These results
support the hypothesis that the singleton can serve as an outlet
beyond the inherited first position. The trained comparisons do not
isolate the contribution of this head to downstream performance.

\paragraph{Paired training runs on a separate subset.}
For each of seeds 43, 44, and 45, we train separate Qwen3-1.7B
models under BD and \method{}@0. All six runs use FlexAttention
throughout and the same 10,000 Step-3.5-Flash-SFT records sampled
at random from sequences of 12,288--16,383 tokens without quality
screening. The distinct training subsets limit direct comparison
of effect sizes across Tables~\ref{tab:qwen_singleton_placement}
and~\ref{tab:qwen_three_seeds}.

The within-seed gain is positive in all three pairs
(Table~\ref{tab:qwen_three_seeds}) and averages $8.34\pm1.89$
percentage points (mean $\pm$ sample standard deviation).
Variable tracking contributes 6.06 points to this mean.
To maintain a common attention backend across seeds,
we retrained both seed-43 models using FlexAttention throughout.
Appendices~\ref{app:additional_qwen} and~\ref{app:seed_tasks} document run selection,
score precision, and task-level differences.

\begin{table}[!tb]
\centering
\begingroup
\footnotesize
\setlength{\tabcolsep}{4.5pt}
\begin{tabular}{cccc}
\toprule
Seed & Standard BD & \method{}@0 & Gain (pp) \\
\midrule
43 & 61.18 & \textbf{71.70} & $+10.52$ \\
44 & 64.52 & \textbf{71.77} & $+7.25$ \\
45 & 64.55 & \textbf{71.79} & $+7.24$ \\
\bottomrule
\end{tabular}
\endgroup
\caption{\textbf{Qwen3-1.7B on the long-sequence subset.}
Scores at step 2,500 average eight RULER-16K tasks with 100
questions per task and up to 1,024 new tokens per question.
Gains are within-seed differences in percentage points.}
\label{tab:qwen_three_seeds}
\end{table}

\paragraph{First-block geometry.}
Table~\ref{tab:first_block_size} further characterizes this structural
condition by varying the first-block size at evaluation time.
\method{} remains higher across all tested sizes, while both checkpoints
obtain their highest RULER-16K score with a first-block size of one.
At this size, both checkpoints use the same singleton evaluation geometry,
yet the \method{}-trained checkpoint retains a 2.64-point advantage.
The 4.01-point RULER gap in Table~\ref{tab:main_transfer_controls}
uses distinct default evaluation schedules.
One possible explanation is that maintaining a stable singleton outlet
throughout training provides a more favorable adaptation trajectory, whose
benefit persists under matched evaluation geometry.
Appendix~\ref{app:ling_stage} compares enabling \method{} at
inference only, from SFT onward, or from CPT onward, with identical
\method{} evaluation for all three conditions.

\begin{table}[!htbp]
\centering
\begingroup
\footnotesize
\setlength{\tabcolsep}{3.5pt}
\begin{tabular}{lccccc}
\toprule
First-block size & 1 & 2 & 4 & 8 & 32 \\
\cmidrule(r){1-1}
\cmidrule(lr){2-2}\cmidrule(lr){3-3}\cmidrule(lr){4-4}
\cmidrule(lr){5-5}\cmidrule(l){6-6}
Standard BD & 86.12 & 85.14 & 85.50 & 85.02 & 84.75 \\
\textbf{\method{}} & \textbf{88.76} & \textbf{85.98} & \textbf{88.71} &
\textbf{88.16} & \textbf{87.89} \\
\bottomrule
\end{tabular}
\endgroup
\caption{\textbf{\method{} remains higher across evaluation-time
first-block sizes.}
The two rows are Ling checkpoints trained under standard BD and
\method{}@0, respectively, using 500B CPT followed by SFT.
Evaluation splits the first 32 positions into blocks of sizes
$[n,32{-}n]$ for both checkpoints; $n=32$ leaves the first block unsplit.
Both trained checkpoints obtain their highest RULER-16K score with a
first-block size of one.
Bold marks the higher score within each FBS column.}
\label{tab:first_block_size}
\end{table}

\subsection{\method{} Gains Recur across Transfer Budgets}
\label{subsec:budget_transfer}

In our final experiment, we examine how the task advantage of \method{}
evolves along the Ling transfer trajectory.
The complete comparison in Section~\ref{subsec:trained_transfer} uses the
500B checkpoint.
This choice balances transfer gains and knowledge retention;
Appendix~\ref{app:checkpoint_selection} provides the corresponding
500B--700B comparison.
We additionally compare standard BD and \method{} at 100B, 200B, and 700B
using MMLU-Pro and IFEval, the two benchmarks available at all four reported
budgets.
The results are summarized in Table~\ref{tab:budget_transfer}.

\begin{table}[!htb]
\centering
\begingroup
\footnotesize
\setlength{\tabcolsep}{1.8pt}
\begin{tabular*}{\columnwidth}{@{\extracolsep{\fill}}ccccccc@{}}
\toprule
& \multicolumn{3}{c}{MMLU-Pro} & \multicolumn{3}{c}{IFEval} \\
\cmidrule(lr){2-4}\cmidrule(l){5-7}
CPT & BD & \method{}@0 & $\Delta$ & BD & \method{}@0 & $\Delta$ \\
\midrule
100B & \textbf{44.67} & 43.70 & $-0.97$ & 61.55 & \textbf{62.29} & $+0.74$ \\
200B & 47.18 & \textbf{48.58} & $+1.40$ & 62.85 & \textbf{65.80} & $+2.95$ \\
500B & 46.57 & \textbf{49.54} & $+2.97$ & 64.33 & \textbf{65.25} & $+0.92$ \\
700B & 48.78 & \textbf{49.26} & $+0.48$ & 62.11 & \textbf{67.28} & $+5.17$ \\
\bottomrule
\end{tabular*}
\endgroup
\caption{\textbf{\method{} gains recur across the Ling transfer
trajectory.}
MMLU-Pro and IFEval scores at four Ling CPT budgets.
$\Delta$ denotes \method{}@0 minus standard BD; bold marks the higher observed
score within each matched comparison.}
\label{tab:budget_transfer}
\end{table}

On IFEval, \method{} scores higher at all four budgets, with improvements of
0.74, 2.95, 0.92, and 5.17 points.
On MMLU-Pro, it scores higher at 200B, 500B, and 700B by 1.40, 2.97, and 0.48
points, while standard BD is 0.97 points higher at 100B.
Overall, the \method{} checkpoint obtains the higher score in seven of the
eight matched budget--benchmark comparisons.

The size of the observed difference varies across checkpoints, while the
positive direction recurs from early to late stages of the transfer
trajectory.
These results extend the 500B comparison: the task advantage associated with
preserving the singleton outlet appears at multiple stages of adaptation
rather than at a single selected checkpoint.
The variation across budgets further motivates studying how the value of
structural-role compatibility evolves during AR-to-BD transfer.

\FloatBarrier
\section{Related Work}
\label{sec:related_work}

\paragraph{AR-to-diffusion checkpoint transfer.}
Diffusion language models span discrete masked objectives and blockwise
generation
\citep{austin2021structured,shi2024simplified,sahoo2024simple,arriola2025block},
including dense and sparse-MoE systems
\citep{nie2026large,zhu2025lladamoe}.
Recent work reuses autoregressive (AR) checkpoints through continued
pretraining, hybrid factorizations, or joint AR--diffusion objectives
\citep{gong2025scaling,fu2025efficient,tian2025next,cheng2025sdar,
bie2025llada2,bie2026llada2,wu2026fastdllm},
with variants modifying noise, representation alignment, and block scaling
\citep{ye2025dream,peng2026align,xia2026progressive}.
Post-training can further reorganize masked-generation computation
\citep{kong2026mechanism}; we study the preceding conversion boundary.
Standard BD preserves the first position's key/value column for later queries
but replaces its self-only query row with first-block mixing.
At fixed weights, this substitution produces \emph{sink drift}, exposing
\emph{structural-role compatibility} as a distinct transfer requirement.

\paragraph{Dedicated attention outlets in transformers.}
Standard softmax can pressure heads seeking no or partial residual updates to
route attention mass to an outlet \citep{bondarenko2023quantizable};
such sinks can even be necessary on restricted trigger-conditional tasks
\citep{ran2026attention}, while retaining initial-token key/value states
supports windowed decoding \citep{xiao2024efficient}.
In diffusion language models, \citet{zhang2026one} add a dedicated trainable,
self-only, globally visible token and report gains under both AR
initialization and training from scratch with weak position dependence.
SinkBias provides a trainable virtual denominator outlet, whereas Gate scales
the attention output to reduce reliance on sink-like no-op attention
\citep{qiu2026gated,agarwal2025gpt}.
\method{} shares this self-only, globally visible topology but reuses an
existing first-block position to restore the structural conditions for an
existing sink function, without adding tokens or trainable parameters.
Its fixed-weight diagnosis isolates routing disruption at the AR-to-BD
transfer boundary.
This parallels vision-transformer registers, which dedicate capacity to an
internal role otherwise realized in content tokens \citep{darcet2024vision}.

\paragraph{Attention-sink patterns in language models.}
Prior work studies when sinks emerge and why early or non-initial tokens absorb
attention disproportionate to semantic content
\citep{gu2025attention,peng2026emergence,barbero2025llms,yu2024hidden,
wong2025existence}.
Explanations span active--dormant heads, spectral signals, outlier rescaling,
storage, and representational geometry
\citep{guo2024active,cancedda2024spectral,qiu2026unified,sun2024massive,
ranmilo2026mechanistic,zhang2026attention,ruscio2025geometric}.
Because these accounts operate at different explanatory levels, we use
\emph{sink} descriptively for measured absorption rather than assuming
semantic emptiness or a universal formation mechanism
\citep{su2026attention}.
Our \emph{anchor row} instead denotes a visibility-graph condition:
\method{} changes anchor-state construction while preserving softmax and
later-query access to its column.
In trained masked diffusion models, sinks can shift across denoising steps and
layers \citep{rulli2026attention,dai2026floating}, and masking the strongest
sink may cause only modest degradation \citep{rulli2026attention}.
Separate sparse-attention analysis finds persistent vertical patterns without
abnormal initial-token focus under bidirectional attention
\citep{song2026sparse};
our fixed-weight substitution instead isolates the immediate redistribution
and recovery of an inherited AR outlet.

\section{Conclusion}
\label{sec:conclusion}

In this work, we exposed attention sink drift in AR-to-BD checkpoint transfer
in the sparse-MoE Ling setting and observed the same fixed-weight mask
response in selected heads from dense Qwen3 checkpoints.
We described a simple diagnostic by fixing checkpoint weights and inputs and
measuring the change in later-query attention absorbed by the inherited first
column between causal and BD visibility.
Studying this redistribution, we interpreted the inherited attention outlet
as a structural role jointly supported by a self-only state-construction row
and a key/value column visible to later queries.
Following this interpretation, we proposed a simple fix, \method{}, that
supplies such a singleton while leaving every other BD attention row unchanged,
and found that it substantially restores anchor-centered routing, sustains the
recovered pattern through continued pretraining, and scores higher than
standard BD on all six primary metrics in the matched Ling transfer.
Moreover, the same design remains effective under mixed sliding-window/full
attention and at both tested singleton positions in Qwen3-0.6B-Base and
Qwen3-1.7B.
Together, these results demonstrate the generality of \method{} across the
evaluated model architectures, attention topologies, and singleton placements.

\bibliography{references}

\clearpage
\appendix
\setcounter{section}{0}
\setcounter{subsection}{0}
\setcounter{figure}{0}
\setcounter{table}{0}
\setcounter{equation}{0}
\renewcommand{\thesection}{S\arabic{section}}
\renewcommand{\thesubsection}{S\arabic{section}.\arabic{subsection}}
\renewcommand{\thefigure}{S\arabic{figure}}
\renewcommand{\thetable}{S\arabic{table}}
\renewcommand{\theequation}{S\arabic{equation}}
\makeatletter
\setlength{\@dblfptop}{0pt}
\makeatother
\section{Experimental Details and Mechanism Diagnostics}
\label{app:repro_setup}

This appendix supports the experiments reported in the main
paper. It gives the exact mask definition and diagnostic aggregation,
specifies the shared training and evaluation setup, reports the complete
Qwen3 RULER-16K breakdown, and provides representative fixed-weight
\method{}@4 attention maps from additional pretrained AR checkpoints.
Additional analyses cover drift robustness, frozen-weight outlet controls,
per-request inference costs, training-stage comparisons, and checkpoint
selection.

\subsection{Masked Attention Notation}
\label{app:attention_notation}

For layer~$\ell$ and head~$h$, masked attention is
\begin{equation}
\begin{aligned}
z_{ij}^{\ell,h}
&=
\frac{(q_i^{\ell,h})^\top k_j^{\ell,h}}{\sqrt{d_h}}+M_{ij},
\\
A_{ij}^{\ell,h}
&=
\frac{\exp(z_{ij}^{\ell,h})}
{\sum_{r=1}^{T}\exp(z_{ir}^{\ell,h})},
\\
\mathcal{V}_{M}(i)
&=
\{j:M_{ij}=0\}.
\end{aligned}
\label{eq:attention}
\end{equation}
Here $M_{ij}=0$ means that query position~$i$ can attend to key/value position~$j$.
The main text uses only the visible-support view of Eq.~\eqref{eq:attention}; the full expression is included here for completeness.

\subsection{\method{} Mask Definition}
\label{app:reanchor_mask}

Given a standard BD mask $M^{\mathrm{BD}}$, \method{} selects anchor position~$a$ and replaces only its query row:
\begin{equation}
M^{\mathrm{RA}}_{ij}(a)
=
\begin{cases}
0, & (i,j)=(a,a),\\
-\infty, & i=a,\;j\ne a,\\
M^{\mathrm{BD}}_{ij}, & i\ne a.
\end{cases}
\label{eq:reanchor_supp}
\end{equation}
Equation~\eqref{eq:reanchor_supp} leaves every non-anchor row unchanged and makes no separate assignment to column~$a$, so the anchor remains a key/value destination wherever standard BD already exposed it.

The suffix records the zero-indexed anchor row: \method{}@0 uses the first
token (row~0), and \method{}@4 uses the fifth token (row~4).
The default anchor is therefore $a=1$ in one-indexed notation.
For this default anchor and block size~$B$, the schedule changes from $[B,B,B,\ldots]$ to $[1,B{-}1,B,B,\ldots]$.
The singleton is treated as a completed preceding block, so positions $2,\ldots,B$ retain exactly the key/value set they had in the original first BD block: the anchor and the other $B{-}1$ positions.
In the released Qwen training code, each logical position has noisy
and clean copies. The visibility change applies to both copies of the
anchor query. The data collator excludes the configured position from
corruption and reconstruction targets in both BD and \method{}
(index 0 for BD and \method{}@0, index 4 for \method{}@4).
Only masked assistant targets in the noisy view contribute to the loss.
When both positions are in the unsupervised prompt, this exclusion
leaves the set of eligible targets unchanged.

For \method{}@4 in a 32-token first block, only token~5 is self-only.
Tokens~1--4 and~6--32 retain the standard BD visibility mask.
In the evaluated Qwen setup, the prefill stage processes prompt anchors
without an additional forward pass.

\paragraph{Elementwise mask equivalence.}
The one-row claim follows directly from Eq.~\eqref{eq:reanchor_supp}.
For every non-anchor query $i\ne a$ and every key position~$j$,
\begin{equation}
M^{\mathrm{RA}}_{ij}(a)=M^{\mathrm{BD}}_{ij}.
\label{eq:nonanchor_row_equivalence}
\end{equation}
For the anchor column, standard BD already exposes the anchor to itself and to the same later queries, and
\begin{equation}
M^{\mathrm{RA}}_{ia}(a)=M^{\mathrm{BD}}_{ia}
\qquad\text{for every query }i.
\label{eq:anchor_column_equivalence}
\end{equation}
Thus the set of mask entries that can differ is confined to the anchor query row:
\begin{equation}
\begin{aligned}
\Delta(a)
&:=
\left\{(i,j):
M^{\mathrm{RA}}_{ij}(a)\ne M^{\mathrm{BD}}_{ij}
\right\},
\\
\Delta(a)
&=
\left\{(a,j):
j\ne a,\;M^{\mathrm{BD}}_{aj}=0
\right\}.
\end{aligned}
\label{eq:mask_difference_support}
\end{equation}
In the default first-block case, this is exactly
$\{(1,2),\ldots,(1,B)\}$.
Equations~\eqref{eq:nonanchor_row_equivalence}--\eqref{eq:mask_difference_support} specify which mask entries change. The updated anchor can still affect other tokens in later layers.

\paragraph{Equivalence of the block schedules.}
Let the original first block be
$\mathcal{B}_1=\{1,\ldots,B\}$.
Standard BD gives every $i\in\mathcal{B}_1$ the visible set
$\mathcal{V}_{\mathrm{BD}}(i)=\mathcal{B}_1$.
Under the schedule $[1,B{-}1,B,\ldots]$, the first singleton is
$\mathcal{B}'_1=\{1\}$ and the remainder is
$\mathcal{B}'_2=\{2,\ldots,B\}$.
The singleton query therefore has
$\mathcal{V}_{\mathrm{RA}}(1)=\{1\}$.
For every $i\in\mathcal{B}'_2$, the visible set is the union of the completed singleton and the current block,
\[
\mathcal{V}_{\mathrm{RA}}(i)
=
\mathcal{B}'_1\cup\mathcal{B}'_2
=
\mathcal{B}_1
=
\mathcal{V}_{\mathrm{BD}}(i).
\]
For every later block, $\mathcal{B}'_1\cup\mathcal{B}'_2$ is the same completed prefix as the original $\mathcal{B}_1$, so its visibility is also unchanged.
The schedule notation and the elementwise definition in Eq.~\eqref{eq:reanchor_supp} therefore implement the same one-row intervention.

\subsection{Fixed-Weight Diagnostic Aggregation}
\label{app:fig1_aggregation}

All three conditions in Figure~2 reuse the same AR checkpoint parameters, tokenized diagnostic inputs, valid-query rule, and per-layer head population.
Only the visibility mask changes.
Let $\mathcal{D}=\{x_n\}_{n=1}^{800}$ be the fixed collection of clean benchmark inputs spanning the evaluated domains, and let $\mathcal{H}_{\ell}$ contain all attention heads at layer~$\ell$.
For each input, $\mathcal{Q}(x_n)$ contains the non-padding query positions admitted by the extraction rule, and first-column absorption excludes the anchor's self term:
\begin{equation}
s_{a,m}^{\ell,h}(\theta,M_m,x_n)
=
\frac{1}{|\mathcal{Q}(x_n)|}
\sum_{\substack{i\in\mathcal{Q}(x_n)\\i\ne a}}
A_{ia,m}^{\ell,h}.
\label{eq:fig1_column_absorption}
\end{equation}
For condition $m\in\{\mathrm{AR},\mathrm{BD},\mathrm{RA}\}$, the plotted center at layer~$\ell$ is the arithmetic mean
\begin{equation}
\widehat{S}_{\mathrm{pri},m}^{\ell}
=
\frac{1}{800|\mathcal{H}_{\ell}|}
\sum_{n=1}^{800}
\sum_{h\in\mathcal{H}_{\ell}}
s_{a,m}^{\ell,h}(\theta,M_m,x_n).
\label{eq:fig1_layer_aggregate}
\end{equation}
The corresponding sample standard deviation is
\begin{equation}
\widehat{\sigma}_{\mathrm{pri},m}^{\ell}
=
\sqrt{
\frac{
\displaystyle
\sum_{n=1}^{800}
\sum_{h\in\mathcal{H}_{\ell}}
\left(
s_{a,m}^{\ell,h}(\theta,M_m,x_n)
-
\widehat{S}_{\mathrm{pri},m}^{\ell}
\right)^2
}{
800|\mathcal{H}_{\ell}|-1
}
}.
\label{eq:fig1_layer_std}
\end{equation}
The statistical unit is an input--head pair $(x_n,h)$.
The same $\mathcal{D}$, $\mathcal{H}_{\ell}$, tokenization, and query set are reused for all three masks, so the plotted condition contrast is paired at the input--head level.
Figure~2 plots
$\widehat{S}_{\mathrm{pri},m}^{\ell}\pm
\widehat{\sigma}_{\mathrm{pri},m}^{\ell}$.
The bands summarize heterogeneity across the diagnostic input--head
population; they are not confidence intervals, standard errors, or estimates
of training-seed variation.

\subsection{Sink-Drift Metric Details}
\label{app:drift_metric}

Let $\mathcal{T}(x)$ be the non-padding token positions in input~$x$, let
$a$ be the inherited anchor, and define
$\mathcal{T}_{-a}(x)=\mathcal{T}(x)\setminus\{a\}$.
For each layer-head pair, we select non-primary sink-like positions using
\begin{equation}
\begin{aligned}
\tau_s^{\ell,h}(x)
&=
\operatorname{P}_{70}\!\left\{s_r^{\ell,h}:r\in\mathcal{T}_{-a}(x)\right\},
\\
\tau_v^{\ell,h}(x)
&=
\operatorname{P}_{30}\!\left\{\|v_r^{\ell,h}\|_2:r\in\mathcal{T}_{-a}(x)\right\},
\\
c_j^{\ell,h}(x;M)
&=
\mathbf{1}\!\left[s_j^{\ell,h}>\tau_s^{\ell,h}\right]\,
\mathbf{1}\!\left[\|v_j^{\ell,h}\|_2<\tau_v^{\ell,h}\right].
\end{aligned}
\label{eq:sink_indicator}
\end{equation}
The value-norm threshold is a diagnostic proxy for low-contribution outlets; it does not assume that selected positions are value-free.
The evaluated heads remain fixed across masks.
Within each input and head, selection is applied to non-anchor, non-padding
tokens with absorption above P70 and value norm below P30; the selected token
positions may differ across masks.

For the training trajectory, let
$u=(x_n,\ell,h)$ index an input--head observation, with each head identified
by its layer, and let $\mathcal{U}$ contain all such observations from the
fixed 800-sequence diagnostic collection.
Define its primary and selected non-primary absorption as
\[
p_u=s_a^{\ell,h},
\qquad
q_u=
\sum_{j\in\mathcal{T}_{-a}(x)}
c_j^{\ell,h}(x;M)s_j^{\ell,h},
\]
and its observation-level drift score as
\begin{equation}
d_u(\theta,M)
=
\frac{q_u}{p_u+q_u+\epsilon}.
\label{eq:per_pair_drift}
\end{equation}
Here $\epsilon>0$ is a numerical stabilizer shared across observations and
attention conditions.
The trajectory is aggregated directly over these observation-level ratios:
\begin{equation}
\begin{aligned}
\widehat{D}_{\mathrm{drift}}
&=
\frac{1}{|\mathcal{U}|}\sum_{u\in\mathcal{U}}d_u,
\\
\widehat{\sigma}_{\mathrm{drift}}
&=
\sqrt{
\frac{
\sum_{u\in\mathcal{U}}
\left(d_u-\widehat{D}_{\mathrm{drift}}\right)^2
}{
|\mathcal{U}|-1
}
}.
\end{aligned}
\label{eq:drift_aggregate}
\end{equation}
At each checkpoint, the main-paper training trajectory reports
$\widehat{D}_{\mathrm{drift}}\pm\widehat{\sigma}_{\mathrm{drift}}$.
As in the fixed-weight diagnostic, the band summarizes heterogeneity across
the diagnostic population rather than confidence, seed, or run-to-run
uncertainty.

\paragraph{Robustness on a frozen Qwen checkpoint.}
On a frozen Qwen BD checkpoint, we compare BD and \method{}@0 using 800
clean inputs and all attention heads.
At P70/P30, primary absorption~$p$ changes from 0.49\% to 32.63\%, while
selected non-primary absorption~$q$ changes from 30.9\% to 13.83\%; neither
condition has empty selected sets.
Across absorption thresholds P60/P70/P80 and value-norm thresholds
P20/P30/P40, \method{}@0 reduces drift by 0.54--0.68.
All paired-input bootstrap 95\% confidence intervals for the
BD-minus-\method{} drift difference lie above zero.
The ordering BD $>$ \method{} also persists across all nine threshold pairs
after excluding empty selected sets or fixing candidate positions.

\subsection{Query-Dominant Dimension Diagnostics}
\label{app:query_dominant_dims}

The available records do not establish whether the original
Figure~S1 panels used the same query tensor. Both revised panels
derive from a single causal forward pass of frozen Qwen3-1.7B on
the 64-token input in Figure~4.
Among the 63 subsequent queries, 46 assign maximal attention to
key~0. Dimensions 100 and 74 have the largest mean absolute query
values (6.16 and 4.83). For these dimensions the mean signed product
for key~0 is lower than the mean for keys 1--63 by 0.79 and 0.18,
respectively.
The largest positive difference,
$\bar Q_d(K_{0d}-\bar K_{1:63,d})\approx54.74$, occurs at dimension~123,
which ranks sixth by query magnitude.
Thus, in this head, query magnitude alone does not identify the
largest contributions favoring the first key. This observation is specific to one head and one input.

\begin{figure*}[t]
\centering
\includegraphics[width=\textwidth]{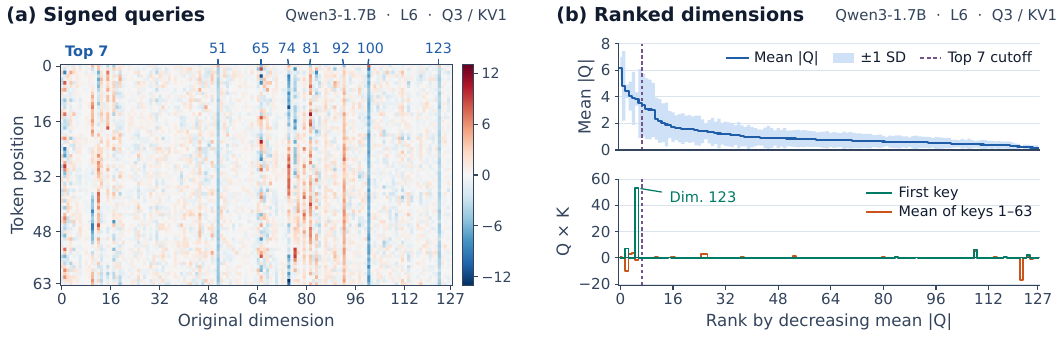}
\caption{\textbf{Query magnitude and key alignment in Qwen3-1.7B.}
Both panels use the same queries and keys after head normalization
and RoPE (layer~6, query head~3, KV head~1, zero-based).
(a) Signed queries in the original dimension order. Blue labels mark
the seven dimensions with the largest mean absolute query values.
(b) The upper plot sorts all 128 dimensions by mean $|Q_{id}|$ over
64 positions. The band spans one population standard deviation on
either side of each mean. The dashed line separates the top seven.
The lower plot uses the same order to compare $\bar Q_d K_{0d}$ with
$\bar Q_d\bar K_{1:63,d}$. Bars denote means over all queries and
over keys 1 through 63, respectively. These signed products omit
attention scaling and masking.}
\label{fig:app_query_dominant_dims}
\end{figure*}

\subsection{Setup and Aggregation}
\label{app:setup_aggregation}

\paragraph{Base checkpoint and BD conversion.}
We start from the sparse 16B autoregressive MoE checkpoint
\texttt{inclusionAI/\allowbreak Ling-mini-base-2.0}.
We convert this AR checkpoint to a BD language model through the CPT--SFT
transfer specified below; the dense Qwen transfers use a separate limited-SFT
setting.
The standard BD mask lets each token attend to all previous completed blocks and to tokens inside its current denoising block.
\method{}@0 changes only the anchor row: the first token attends only to itself while remaining visible as a key/value destination for later valid queries.
In block notation, the default conversion is $[B,B,B,\ldots]\rightarrow[1,B-1,B,\ldots]$.

\paragraph{Training stages.}
CPT uses 8K training sequences, and SFT uses 16K training sequences; no training stage uses sequences longer than 16K.
We report downstream task evaluations at CPT budgets of 100B, 200B, 500B, and 700B tokens.
For the original Ling comparisons, the same visibility rule is used during
CPT, SFT, and evaluation, with a training block size of 32 throughout CPT and
SFT.
The stage-dependent conditions are specified separately in
Appendix~\ref{app:ling_stage}.

\paragraph{Data availability.}
The Ling CPT and SFT corpora used in the primary transfer are not publicly
available and are not redistributed with this submission.
The publicly released source checkpoint, evaluation benchmarks, and Qwen SFT
data source are cited at their official locations.
The released Qwen example includes training code and a local
implementation of the OpenCompass RULER substring evaluator.
The three-seed summaries report task scores and data hashes.
Independent rescoring requires the individual predictions.

\paragraph{Dense Qwen transfers.}
In main-paper Table~3 we fine-tune two dense checkpoints,
\texttt{Qwen/\allowbreak Qwen3-0.6B-Base} and \texttt{Qwen/\allowbreak Qwen3-1.7B}.
Both settings use the same sampled subset of the publicly released
Step-3.5-Flash-SFT data cited in the main paper.
We retain examples whose tokenized length does not exceed the 16K training
limit and randomly sample 10,000 examples from that pool.
Matched conditions share the same sampled records. For Qwen3-1.7B, the original
record IDs, evaluation prompts and complete decoding limits are
missing from the published placement records. The released Qwen3-1.7B example
specifies a separate sample and decoding limits.
Each setting uses 10,000 examples for two epochs, corresponding to 2,500
optimizer steps and 75 warmup steps.
All three attention conditions within a model share seed~42 for training and
data shuffling, AdamW with $\beta_1=0.9$, $\beta_2=0.999$, weight decay~0.1,
maximum gradient norm~1.0, a peak learning rate of $10^{-5}$ with cosine
decay and a 0.03 warmup ratio, global batch size~8, per-GPU microbatch
size~1, and no additional gradient accumulation.
Training uses one node with eight NVIDIA H20 GPUs, FSDP2 full sharding,
BF16 mixed precision, and gradient checkpointing.
The BD configuration uses a 32-token block size, document-level masking,
noise range 0.3--0.8, and mask identifier 151669.
For each checkpoint, we report standard BD, \method{}@0, and \method{}@4.
The two \method{} variants isolate zero-indexed anchor rows~0 and~4,
respectively, throughout SFT and evaluation. The historical label
\texttt{sinkmask\_4th} corresponds to \texttt{reanchor4} in the
released code (the fifth token).
All three conditions use the same RULER-16K configuration.

\paragraph{Attention variants and controls.}
The main baseline is standard full-attention BD.
\textsc{SinkBias} adds a per-head virtual denominator bias and is used as a virtual-denominator control.
\textsc{Gate} applies a query-dependent sigmoid gate to the SDPA output and is used as a control that reduces reliance on sink-like no-op attention.

\paragraph{Sparse-window setting.}
Sparse-window ablations use sliding-window attention (SWA).
All conditions use a 512-token window and a 4:1 SWA-to-full layer ratio,
followed by SFT after 100B tokens of CPT.
The policies jointly vary outlet construction and layer coverage.
StreamingLLM and \method{} both retain one anchor KV beyond the local
window, with self-only anchor coverage of 80\% and 100\% of layers,
respectively.

\begin{table*}[t]
\centering
\begingroup
\scriptsize
\setlength{\tabcolsep}{1.7pt}
\begin{tabular*}{\textwidth}{@{\extracolsep{\fill}}lrrrrrrrrr@{}}
\toprule
Setting &
\shortstack{NIAH\\single} &
\shortstack{NIAH\\multikey} &
\shortstack{NIAH\\multiquery} &
\shortstack{NIAH\\multivalue} &
QA-1 & VT & FWE & CWE & RULER-16K \\
\midrule
Qwen3-0.6B-Standard-BD
& 94.0 & 74.0 & 48.5 & 41.0 & 57.0 & 30.8 & 20.0 & 6.6 & 46.49 \\
Qwen3-0.6B-\method{}@0
& 96.0 & 71.0 & 50.5 & 38.0 & 57.0 & 33.4 & 23.0 & 7.5 & 47.05 \\
Qwen3-0.6B-\method{}@4
& 95.0 & 73.0 & 50.5 & 47.25 & 54.0 & 32.4 & 20.33 & 7.1 & 47.45 \\
\addlinespace[1pt]
Qwen3-1.7B-Standard-BD
& 98.0 & 100.0 & 93.8 & 85.8 & 62.0 & 55.6 & 60.0 & 25.3 & 72.56 \\
Qwen3-1.7B-\method{}@0
& 99.0 & 97.0 & 95.2 & 89.2 & 66.0 & 53.6 & 61.7 & 25.6 & 73.41 \\
Qwen3-1.7B-\method{}@4
& 99.0 & 99.0 & 94.2 & 85.5 & 66.0 & 54.4 & 64.0 & 26.6 & 73.59 \\
\bottomrule
\end{tabular*}
\endgroup
\caption{\textbf{Complete RULER-16K results for the trained singleton
placements.}
The RULER-16K score is the arithmetic mean of the displayed
subtask percentages, rounded to two decimal places.}
\label{tab:app_qwen_ruler_breakdown}
\end{table*}

\paragraph{Evaluation and averages.}
We report percentages, with higher scores indicating better performance.
The Ling and Qwen placement comparisons use one trained checkpoint
per condition. We evaluate each checkpoint once with greedy block
decoding, threshold 0.95, and evaluation seed~42. Matched conditions
use the same prompts, example order, decoding limits and evaluator.
Table~4 in the main paper reports three Qwen3-1.7B training seeds
on a different subset.

The averages in main-paper Tables~1 and~2 give equal weight to the
six and four task columns, respectively. Table~3 averages the displayed
subtask scores in Table~\ref{tab:app_qwen_ruler_breakdown}.
Appendix~\ref{app:additional_qwen} details the rounding in Table~4.
Our Qwen evaluations measure RULER-16K gains over BD. Estimating how
much source capability is retained would require a matched AR reference.

\subsection{Dense Qwen RULER-16K Results}
\label{app:qwen_ruler_breakdown}

Table~\ref{tab:app_qwen_ruler_breakdown} breaks down main-paper
Table~3 by task. Within each model, BD and both singleton placements
share the SFT data and optimization procedure.
The observed \method{}@4 advantage over \method{}@0 is 0.40
percentage points for Qwen3-0.6B-Base and 0.18 for Qwen3-1.7B.
A single seed per placement precludes estimation of the
variability of this ranking across training runs.

\FloatBarrier

\subsection{Representative Cross-Model \method{}@4 Maps}
\label{app:cross_model_shifted}

\begin{figure*}[!t]
\centering
\includegraphics[width=0.98\textwidth]{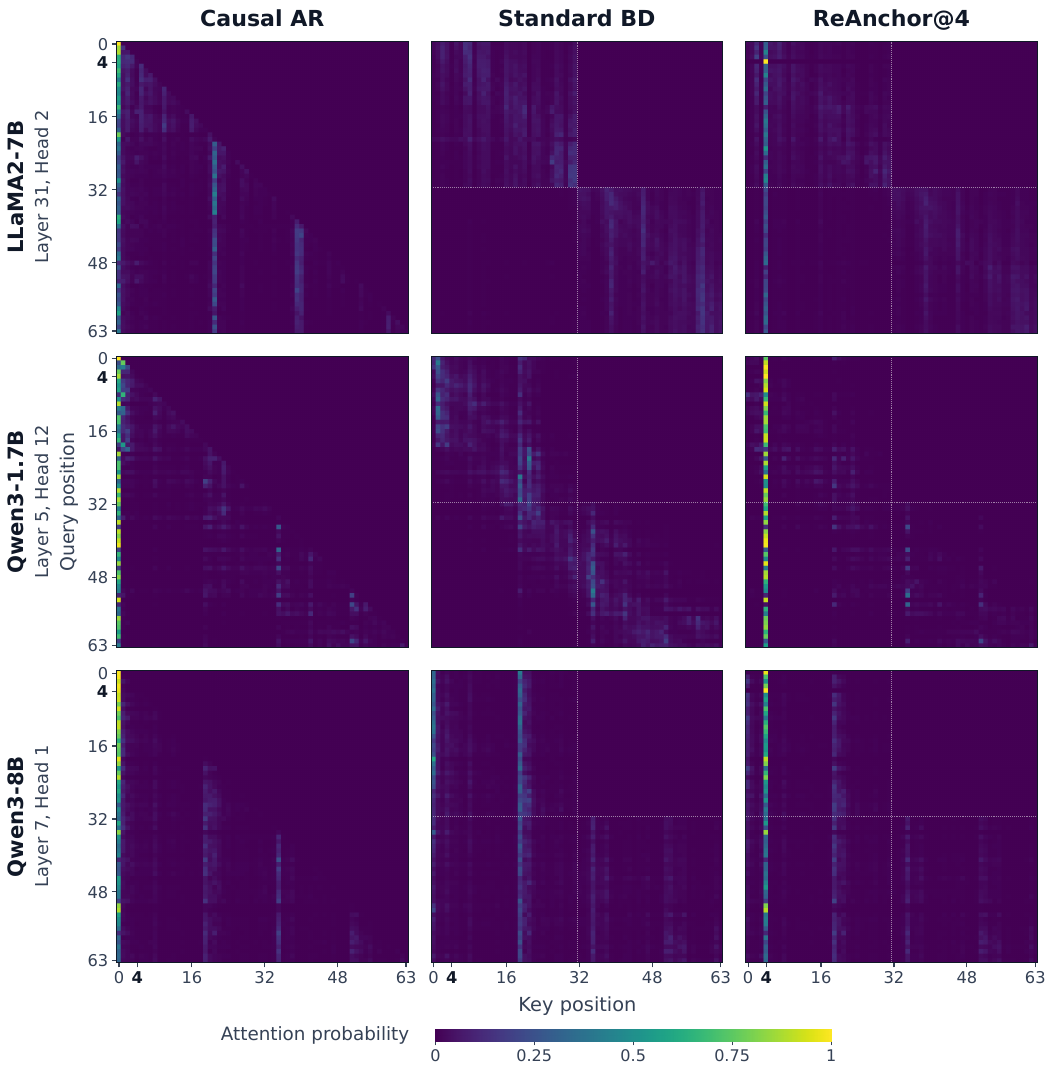}
\caption{\textbf{Attention under three visibility masks before BD training.}
Columns show causal AR, standard BD and inference-only \method{}@4.
Rows show LLaMA2-7B (layer 31, head 2), Qwen3-1.7B (layer 5, head 12)
and Qwen3-8B (layer 7, head 1). All indices start at zero.
Dashed lines mark the 32-token block boundary. All panels use the
same linear probability scale.}
\label{fig:app_cross_model_shifted}
\end{figure*}

The original \method{}@4 maps exhibited concentrated attention
near index~3. The rendered images do not uniquely identify the
underlying mask. Figures~4 and~\ref{fig:app_cross_model_shifted}
report new measurements on a passage
beginning \emph{A small library keeps a record of books}.
Each model uses its first 64 tokens without special tokens or a chat
template. Position IDs run from 0 to 63. Within a model we fix the
weights, token IDs, positions, layer and head. Standard BD uses
32-token blocks. The \method{}@4 mask changes only query row~4,
restricting its visibility to key~4. The fifth token is the word \emph{a}
for all three tokenizers. The Qwen3-1.7B BD and \method{}@4 matrices
are identical to those in Figure~4.

Equation~1 of the main paper excludes the diagonal from each
column sum and retains all 64 queries in the denominator. Absorption peaks at key~0 under causal attention
and at key~4 under \method{}@4 in all three heads.
Under standard BD it peaks at keys 59, 19 and 19 in figure order.
Under \method{}@4, 62 of 63 non-anchor queries in LLaMA2-7B and
60 of 63 in each Qwen model assign maximal attention to key~4.
The selected heads and single input provide no estimate of
prevalence across heads or persistence after training.
In a separate indexing control, restricting only row~3 shifted
the absorption maximum to key~3 in both Qwen heads.

\subsection{Additional Qwen Experiments}
\label{app:additional_qwen}

\paragraph{Training subset and repeated runs.}
Main-paper Table~4 uses a separate sample of 10,000 Step-3.5-Flash-SFT
records with native lengths of 12,288--16,383 tokens. For seeds 43,
44 and 45, we train BD and \method{}@0 separately from Qwen3-1.7B on
the same records. Each run uses FlexAttention for both epochs
(2,500 updates, global batch 8, peak learning rate $10^{-5}$,
75 warmup steps and cosine decay).
We evaluate the final checkpoints on the same 100 questions per task.
Decoding uses FP32, greedy updates, block size 32, threshold 0.95,
seed 42 and thinking disabled. Each task allows up to 1,024 new tokens
with early stopping at EOS. The recorded 16K limit applies to the
input, with up to 17,344 block-aligned tokens including output.
The released \texttt{paper} configuration uses seed~42 for training,
a broader length range, and task-specific limits of 64, 160, or 192
new tokens within a total budget of 16,384 tokens.

\paragraph{Run selection.}
The original seed-43 runs used scaled dot-product attention in
the first epoch and FlexAttention after resumption. Their BD and
\method{}@0 scores were 63.85 and 71.67. Table~4 uses the two
seed-43 models retrained with FlexAttention throughout. All four
original runs for seeds~44 and~45 used FlexAttention in both epochs
and were retained.

\paragraph{Precision and pairing.}
The displayed condition scores in Table~4 are reproduced by
averaging the eight two-decimal task scores (\texttt{oc\_score})
and rounding half up to two decimal places. For seed~44 these
means are 64.515 and 71.765. The corresponding means from unrounded
task scores (\texttt{avg\_score}) are 64.514583 and 71.764583
to six decimal places. The paired differences and their sample
standard deviation use the unrounded means.
Table~\ref{tab:seed_tasks} reports the task-level differences.

\paragraph{Immediate compatibility at frozen BD weights.}
For each of the three seeds, we freeze the BD checkpoint and apply
\method{} or SinkBias ($\beta=0$) at inference.
The comparison tests immediate compatibility with existing weights.
Table~\ref{tab:app_qwen_frozen} reports three-seed means for these
inference-only interventions, separately from the trained \method{}
conditions in main-paper Table~4.
The mean difference relative to BD is $+2.91$ percentage points
for \method{} and $-0.38$ for SinkBias. The aggregate scores do
not establish whether the ordering holds for each seed.

\begin{table}[!htbp]
\centering
\begingroup
\footnotesize
\setlength{\tabcolsep}{4pt}
\begin{tabular}{lrr}
\toprule
Inference condition & RULER-16K & Change from BD \\
\midrule
BD & 63.42 & --- \\
\method{} & 66.33 & $+2.91$ \\
SinkBias ($\beta=0$) & 63.04 & $-0.38$ \\
\bottomrule
\end{tabular}
\endgroup
\caption{\textbf{Immediate compatibility with frozen Qwen3-1.7B BD
weights.} RULER-16K scores are means across three seeds. Each inference
condition uses the same frozen BD checkpoint for a given seed. Changes are
percentage points relative to BD.}
\label{tab:app_qwen_frozen}
\end{table}

\paragraph{Comparison scope.}
Zhang et al.'s paper appeared in Findings of ACL in July 2026; a matched
comparison with their added-token method was not completed before
submission.
The frozen-weight SinkBias experiment evaluates a virtual outlet and is not
a direct implementation of their added-token method.

\paragraph{Per-request inference costs.}
The request set and decoding limits for
Table~\ref{tab:app_qwen_efficiency} are unspecified. With equal
task counts, the released \texttt{paper} configuration permits
at most 128 new tokens on average, below both reported means.
Unequal output lengths confound the timing comparison.

\begin{table}[!htbp]
\centering
\begingroup
\footnotesize
\setlength{\tabcolsep}{5pt}
\begin{tabular}{lrr}
\toprule
Metric & BD & \method{} \\
\midrule
Model forwards, including prefill & 270.22 & 86.45 \\
Latency, seconds & 32.01 & 12.53 \\
Output tokens & 617.95 & 149.51 \\
\bottomrule
\end{tabular}
\endgroup
\caption{\textbf{Qwen per-request inference costs.} Values are three-seed
per-request means for BD and \method{} in the evaluated workload. Forward
counts include prefill.}
\label{tab:app_qwen_efficiency}
\end{table}

\subsection{Ling Training-Stage Comparisons}
\label{app:ling_stage}

We compare enabling \method{} only at inference, from SFT onward, or from
CPT onward in the Ling 500B setting.
All three \method{} conditions use identical \method{} evaluation.
Table~\ref{tab:app_ling_stage} reports their six-task means alongside
standard BD.

\begin{table}[!htbp]
\centering
\begingroup
\footnotesize
\setlength{\tabcolsep}{5pt}
\begin{tabular}{lr}
\toprule
Condition & Mean-6 \\
\midrule
Standard BD & 63.4 \\
\method{} at inference only & 64.24 \\
\method{} from SFT onward & 65.03 \\
\method{} from CPT onward & 65.47 \\
\bottomrule
\end{tabular}
\endgroup
\caption{\textbf{Enabling \method{} at different transfer stages in Ling
500B.} The three \method{} conditions share identical \method{} evaluation;
the standard-BD row is the baseline. Mean-6 averages the six tasks used in
main-paper Table~1.}
\label{tab:app_ling_stage}
\end{table}

Relative to enabling \method{} only at inference, the six-task
mean increases by 0.79 points when we enable it from SFT and by
1.23 points when we enable it from CPT. These comparisons use one
checkpoint per condition and do not estimate training-seed variability.

\subsection{Checkpoint Selection}
\label{app:checkpoint_selection}

We select 500B to balance transfer gains and knowledge retention.
From 500B to 700B, \method{}'s CMMLU and C-Eval scores decrease by 14.69 and
10.04 points, respectively, suggesting possible catastrophic forgetting.
At 700B, \method{}'s Mean-6 is 65.63, compared with 64.2 for matched BD, a
gain of 1.43 points.

\newpage
\subsection{Task-Level Differences for the Three Seeds}
\label{app:seed_tasks}

Table~\ref{tab:seed_tasks} separates the eight tasks underlying
main-paper Table~4. Variable tracking (VT) contributes 6.06 points
to the 8.34-point mean gain. In a descriptive sensitivity check,
averaging the other seven tasks gives a gain of 2.60 points.
FWE and CWE decline for all three seeds. The aggregate effect
thus depends on task weighting.

Each training seed in Table~4 contributes one paired difference. Across the three
seeds, BD scores average $63.42\pm1.94$ and \method{}@0 scores
average $71.75\pm0.05$ (mean $\pm$ sample standard deviation).
These standard deviations summarize variation across training seeds.
They do not quantify uncertainty across evaluation questions.

\begin{table}[!htbp]
\centering
\begingroup
\footnotesize
\setlength{\tabcolsep}{3.2pt}
\begin{tabular}{@{}lrrrr@{}}
\toprule
Task & Seed 43 & Seed 44 & Seed 45 & Mean \\
\midrule
NIAH single     & $+2.00$ & $-1.00$ & $+1.00$ & $+0.67$ \\
NIAH multikey   & $+11.00$ & $+15.00$ & $+21.00$ & $+15.67$ \\
NIAH multiquery & $+1.75$ & $+1.25$ & $-0.75$ & $+0.75$ \\
NIAH multivalue & $+11.00$ & $+13.25$ & $+17.00$ & $+13.75$ \\
QA-1            & $+14.00$ & $-15.00$ & $0.00$ & $-0.33$ \\
VT              & $+62.20$ & $+55.00$ & $+28.20$ & $+48.47$ \\
FWE             & $-7.67$ & $-7.00$ & $-7.33$ & $-7.33$ \\
CWE             & $-10.10$ & $-3.50$ & $-1.20$ & $-4.93$ \\
\midrule
All eight       & $+10.52$ & $+7.25$ & $+7.24$ & $+8.34$ \\
\bottomrule
\end{tabular}
\endgroup
\caption{\textbf{Paired Qwen3-1.7B differences on the long-record subset.}
Each cell gives \method{}@0 minus standard BD in percentage points.
Means use unrounded scores with equal weights.}
\label{tab:seed_tasks}
\end{table}

\end{document}